\documentclass[letterpaper]{article}
\usepackage[preprint]{aaai2027}
\usepackage[hyphens]{url}
\usepackage{graphicx}
\usepackage{natbib}
\usepackage{caption}
\usepackage{placeins}
\usepackage{booktabs}
\title{Learn to Drive, Then Drive to Learn: Re-Querying World-Model Experts for One Closed-Loop Policy}
\author{
    Yuhang Zhang\textsuperscript{\rm 1},
    Shiyu Fang\textsuperscript{\rm 1},
    Chengkai Xu\textsuperscript{\rm 1},
    Yiming Cui\textsuperscript{\rm 1},
    Jiaqi Liu\textsuperscript{\rm 2},
    Peng Hang\textsuperscript{\rm 1},
    Jian Sun\textsuperscript{\rm 1}\corresponding
}
\affiliations{
    \textsuperscript{\rm 1}College of Transportation, Tongji University\\
    \textsuperscript{\rm 2}Department of Computer Science, UNC Chapel Hill\\
    \{zhangyvhang, sunjian\}@tongji.edu.cn
}

\begin{document}

\maketitle

\begin{abstract}
Learning-based driving policies are commonly trained offline on expert demonstrations. Yet in closed-loop deployment, small action errors at each step will accumulate and eventually lead to states outside the expert data distribution. As such offline demonstrations cannot provide the policy with corrective labels in learner-induced states, a direct remedy is training the final policy online. However, training under sparse, delayed feedback and distinct reward structures is costly in practice. We therefore separate exploration from deployment, proposing Wander, a train-distill-adapt framework. Wander trains interactive scenario experts with world-model reinforcement learning, distills their soft action distributions into a unified Transformer-MoE policy that acts from bounded observation histories, and adapts it through On-Policy Distillation (OPD) by relabeling student-induced closed-loop trajectories with fresh expert action distributions. Across all three stages, Wander encodes the traffic prior that static road context conditions dynamic agent behavior. This factorization structures expert imagination, guides the unified student's MoE routing, and assists the student's further adaptation. On five interactive CARLA tasks, offline distillation achieves 76.8\% mean success; OPD raises this to 90.4\%, whereas continued offline distillation under matched updates drops to 68.5\%.

\end{abstract}

\begin{links}
    \link{Code}{https://github.com/ZyhNoPanic/Wander}
\end{links}

\section{Introduction}

Most learning-based driving policies are trained open loop on fixed expert trajectories and imitate the expert action at corresponding states \citep{hu2023uniad,chitta2023transfuser,sun2025sparsedrive,zhang2025bridgead}. Deployment, however, is closed loop: small imitation errors accumulate and gradually lead the vehicle into states beyond the expert-visited ones, causing the completely wrong decision at some point~\citep{ross2011dagger}. A direct alternative is to train the eventual deployment policy online on its own state distribution, but sparse, delayed rewards in driving tasks make this long-horizon exploration costly \citep{chen2024e2esurvey}. The challenge is therefore to go beyond the limited action samples in an offline corpus without making the final policy itself bear the full cost of online exploration.

One straightforward response is to collect more expert trajectories to broaden coverage, but its essence remains unchanged: a fixed collection of actions at recorded states cannot provide corrective targets after a learner deviates. What is missing is not volume but access to the expert itself. A deviating learner needs supervision along two axes: how the expert ranks the alternatives it did not take (soft action distributions) \citep{rusu2016policy}, and what it would do at states no dataset contains. Both require an interactive teacher policy rather than a larger corpus. Training such teachers with ordinary online RL remains costly, whereas world-model RL learns latent dynamics from collected experience and improves policies in imagined rollouts \citep{hafner2019planet,hafner2020dreamer,hafner2025dreamerv3}, making the required teachers more efficient to obtain.

World-model teachers make interactive supervision attainable, but they are not suited for final control: each teacher maintains a recurrent latent state that must be advanced with its executed actions, and they are usually trained separately because driving scenarios include different interaction and reward regimes; although a single multi-scenario RL policy is possible \citep{li2024think2drive}, shared dense parameters can suffer task interference \citep{yu2020gradient}. The resulting teachers are therefore both stateful and scenario-specific, whereas a final controller must act across scenarios from observation histories alone. Moreover, any transfer based only on pre-collected teacher trajectories remains offline: even the action preferences are available only on teacher-visited states, leaving no corrective supervision after the learner induces a deviation. The remaining challenge is to turn efficient but specialized teachers into one policy while retaining supervision on that policy's own closed-loop state distribution.

\begin{figure}[t]
    \centering
    \includegraphics[
        width=\columnwidth,
    ]{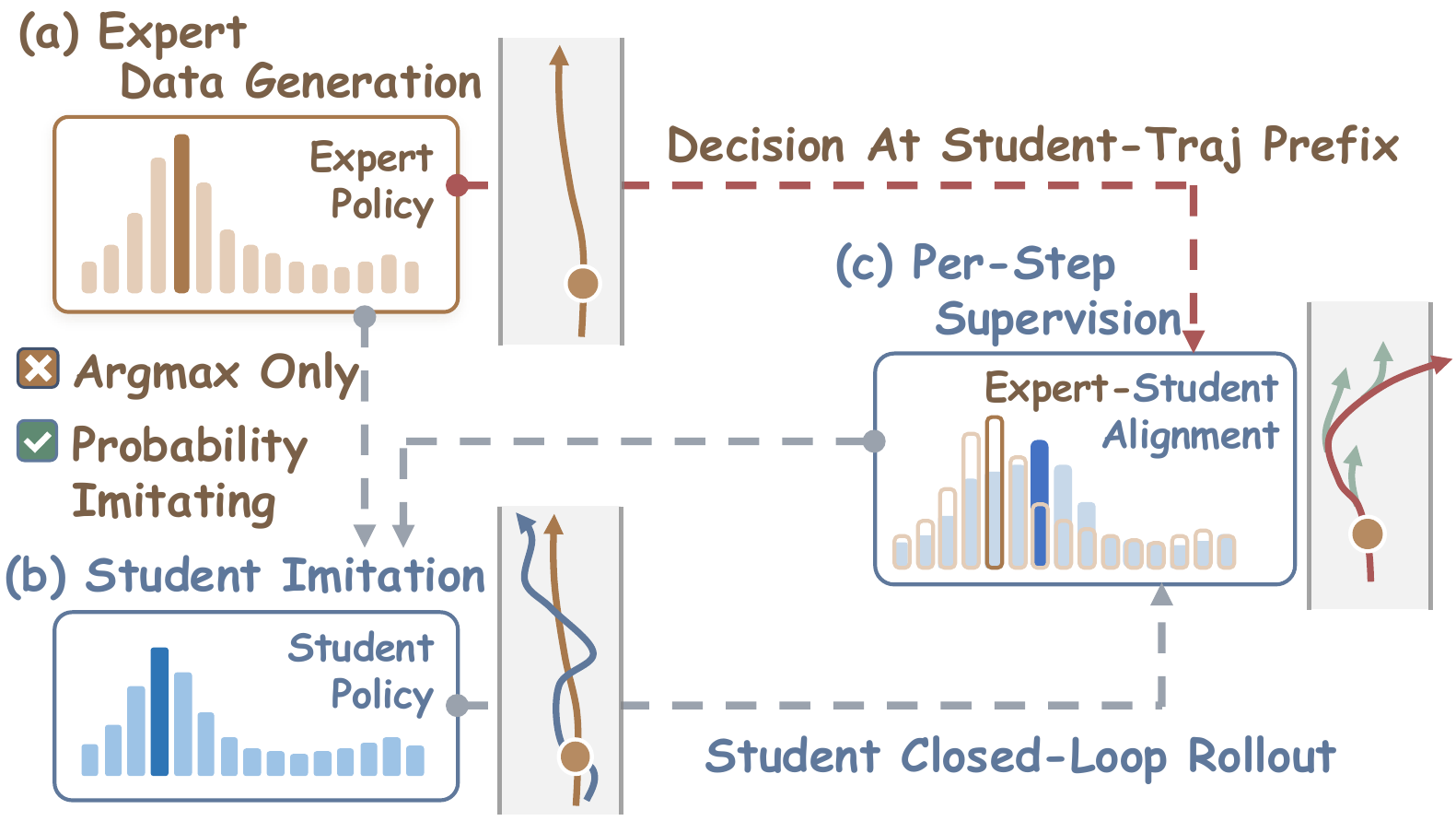}
    \caption{Expert-student relationship in Wander. World-model experts supervise a unified student through soft action distributions, then return during OPD to relabel states induced by the student's closed-loop driving.}
    \label{fig:expert-student-relationship}
\end{figure}

To bridge this supervision gap, we propose Wander, a train-distill-adapt framework that assigns complementary roles to teachers and the final controller. Figure~\ref{fig:expert-student-relationship} illustrates this loop. World-model RL first trains scenario experts into reliable closed-loop policies and provides queryable action distributions. Their behaviors are then distilled into a single Transformer mixture-of-experts (MoE) student that acts across scenarios from bounded observation histories, without maintaining teacher world-model states. Finally, On-Policy Distillation (OPD) continues distillation on expert-labeled student trajectories: we advance the corresponding expert's recurrent state with the student's executed actions and query it for a fresh action distribution, aligning supervision with the state distribution the student itself induces.

Beyond the role decomposition above, Wander also encodes a shared structural prior: in driving task environments, road geometry and route context describe the environment in which surrounding traffic participants (agents) move: traffic does not change the road or route, whereas agent motion depends on both of them and on other agents. A single joint representation would have to infer this directional relation from data, as prior structured world models do \citep{fu2021tia,wang2022denoisedmdp,pan2022isodream}. We instead split the representation into road and agent branches and impose this road-to-agent prior directly throughout the Wander pipeline. It conditions expert dynamics on road context to improve early world-model learning in the simulator-intensive stage, supplies a routing signal for the unified student's MoE capacity, and keeps the student's road branch fixed during OPD so updates focus on interaction-driven deviations.

Our contributions are as follows:

\begin{itemize}
    \item \textbf{Distilling recurrent scenario experts into one student.} We distill the soft action distributions of multiple recurrent world-model experts into one Transformer-MoE policy that drives from a bounded observation window, carrying no world-model state and requiring no scenario identity at inference.
    \item \textbf{On-policy distillation with state-tracked relabeling.} The same experts are brought back to correct the student on the states its own driving induces, precisely where offline supervision vanishes; we advance their recurrent states with the student's executed actions and preserve their preferences over other viable actions through soft distribution labels.
    \item \textbf{A road-to-agent prior shared by all three stages.} Road context is exogenous to, and unidirectionally conditions, surrounding traffic. Specifying this asymmetry instead of learning it improves early expert learning in the simulator-intensive stage, routes the unified student's MoE capacity, and focuses OPD on the agent branch, where closed-loop deviations concentrate.
\end{itemize}

On five interactive CARLA tasks, offline distillation reaches 76.8\% mean success and falls to 68.5\% under further training on the same expert replay, whereas re-querying the experts on states the student itself induces reaches 90.4\% (experts: 97.9\%).

\begin{figure}[t]
    \centering
    \includegraphics[
        width=\columnwidth,
    ]{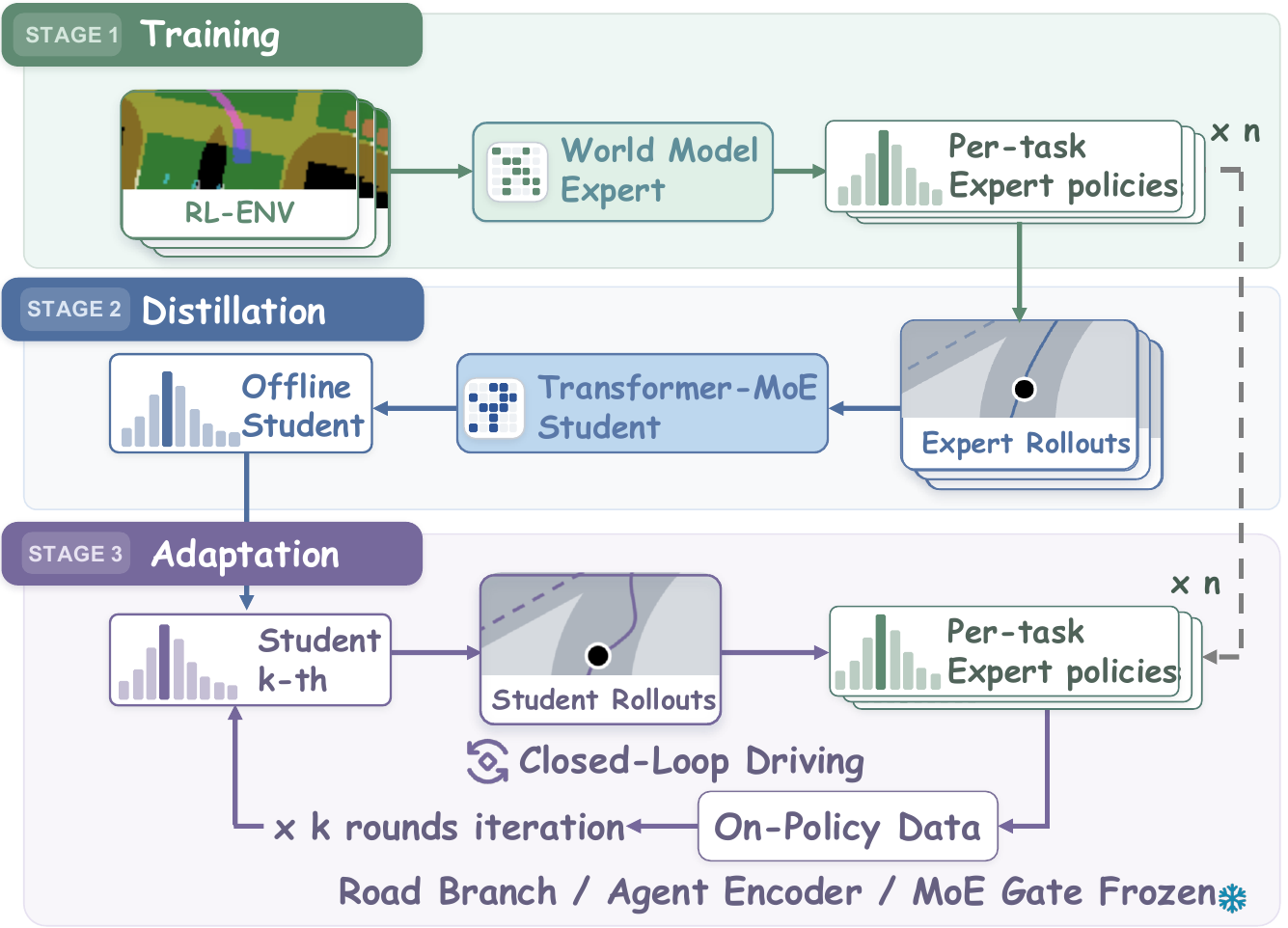}
    \caption{Overview of Wander's train-distill-adapt framework: world-model experts are trained per task, distilled into one Transformer-MoE student, and then reused to relabel the student's own closed-loop rollouts.}
    \label{fig:framework}
\end{figure}

\section{Related Works}

\subsubsection{Learning-Based Autonomous Driving.} Research on learning-based autonomous driving covers both training strategies \citep{chen2024e2esurvey,xu2026survey,xu2026padpolicyawaredatavaluation} and driving capability evaluation \citep{xu2026drivehierarchy}. Planning systems such as UniAD \citep{hu2023uniad}, TransFuser \citep{chitta2023transfuser}, SparseDrive \citep{sun2025sparsedrive}, and BridgeAD \citep{zhang2025bridgead} learn from offline supervision but remain tied to expert-visited states, whereas online RL can learn recovery from policy-induced rollouts at a high simulator cost. World-model RL, including PlaNet \citep{hafner2019planet}, Dreamer \citep{hafner2020dreamer}, and DreamerV3 \citep{hafner2025dreamerv3}, improves sample efficiency by learning a recurrent state-space model (RSSM) and optimizing policies in latent imagination. In driving, CarDreamer \citep{gao2024cardreamer} provides a CARLA world-model platform, Think2Drive \citep{li2024think2drive} applies latent world-model RL in different challenging scenarios, and MILE jointly learns a world model and policy from offline demonstrations \citep{hu2022mile}. Prior structured world models also separate latent variation by task relevance, controllability, or nuisance status \citep{fu2021tia,wang2022denoisedmdp,pan2022isodream}. 
Rather than directly deploying a world-model policy, Wander employs scenario-specific recurrent experts as behavior sources, distribution teachers, and on-policy relabelers while transferring their behavior to a task-agnostic student. In addition, Wander specifies a traffic prior based road-to-agent factorization and encodes it across three stages.

\subsubsection{Policy Distillation and Adaptation.} Learning by Cheating (LBC) \citep{chen2020lbc} and Roach \citep{zhang2021roach} distill supervision from a privileged teacher or BEV RL coach into sensor-based driving policies; although their student phases also query the teacher/coach on student-induced states during on-policy training, they primarily target privileged-to-sensor modality transfer with a single non-recurrent teacher/coach that can be queried directly from the current privileged state. More broadly, multi-teacher policy distillation \citep{rusu2016policy,parisotto2016actormimic,teh2017distral,li2023mpdp,li2026continual} aggregates specialized behaviors into one policy, and MoE backbones \citep{shazeer2017moe} add conditioned capacity for behaviors that conflict across scenarios. At the privileged-BEV decision level considered here, Wander instead consolidates the soft action distributions of multiple recurrent world-model experts into a single task-agnostic Transformer-MoE student.

When distillation is restricted to pre-collected teacher rollouts, however, the student is supervised only on teacher-visited states and may receive no reliable signal after it deviates in closed loop. DAgger-style methods, including the on-policy student training of LBC and Roach, collect learner-induced states and re-query an expert \citep{ross2011dagger,zhang2017safedagger}, and recent on-policy distillation extends this relabeling to teacher-student pipelines \citep{agarwal2024gkd,zhong2026vlaopd}. Wander applies this DAgger-style relabeling principle to multiple recurrent world-model teachers, using soft action distributions to retain the experts' preferences over other viable actions. Each teacher's RSSM state is advanced with the student's executed actions before relabeling student-induced states.

\section{Methodology}

\begin{figure}[t]
    \centering
    \includegraphics[
        width=\columnwidth,
    ]{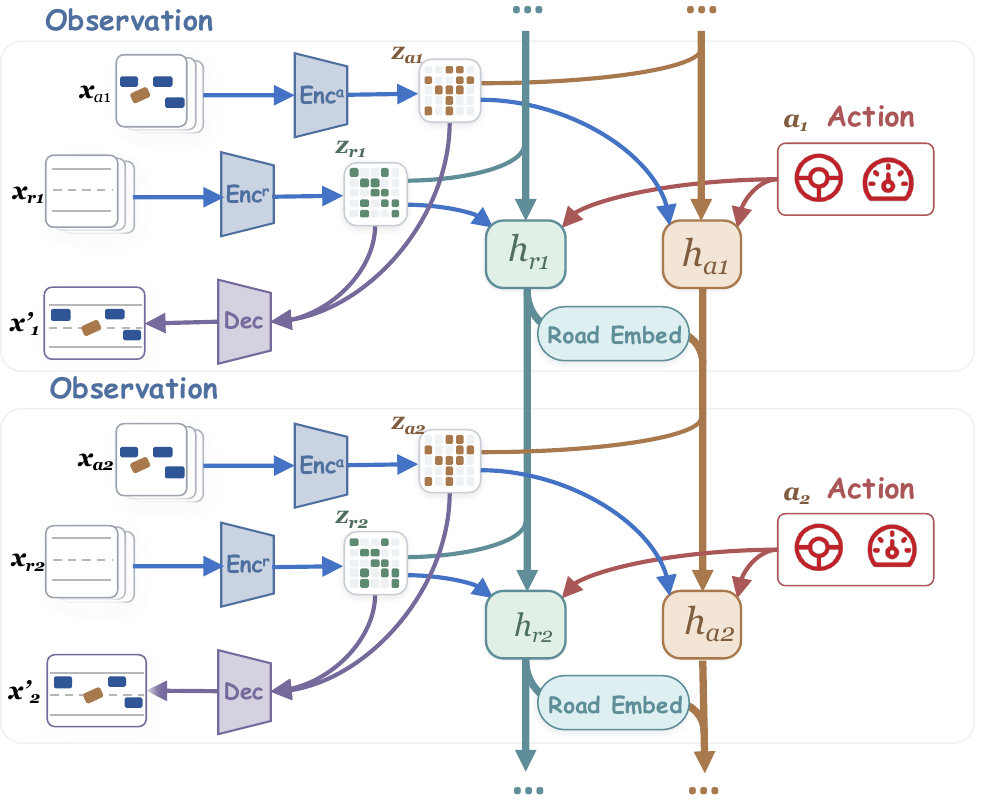}
    \caption{Structured road-to-agent world model. Separate encoders serve the road and agent branches, and at every step the road state supplies a context embedding to the agent transition.}
    \label{fig:world-model}
\end{figure}

\begin{figure*}[t]
    \centering
    \includegraphics[
        width=0.95\textwidth,
    ]{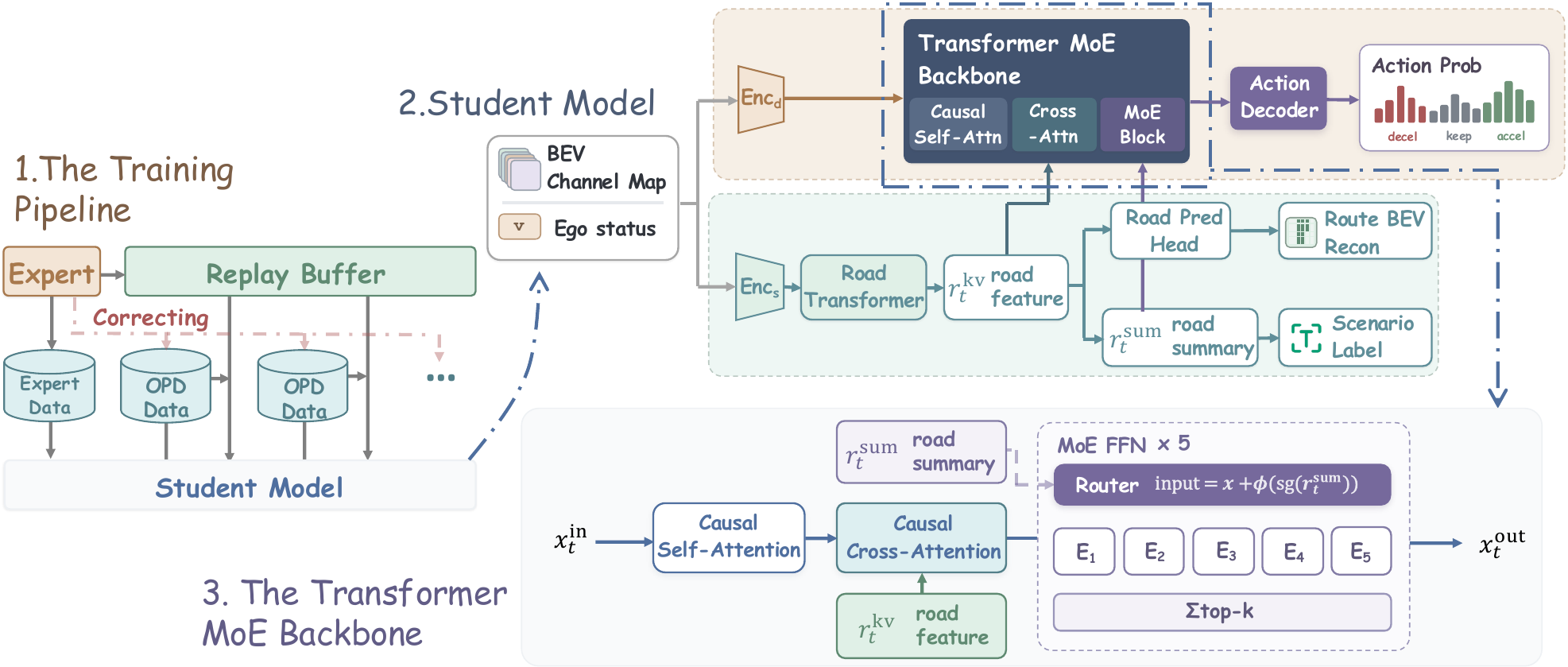}
    \caption{Transformer-MoE student policy: (1) the training pipeline, from offline distillation to successive OPD rounds; (2) the student model with separate road and agent branches; (3) the backbone with road-conditioned Top-$K$ routing.}
    \label{fig:student-policy}
\end{figure*}

Here, we focus on closed-loop planning. Experts and the student share the same privileged BEV states, ego-motion inputs, and discrete action space; Figure~\ref{fig:framework} summarizes the three stages detailed below.

\subsection{Structured World-Model Experts}
We train scenario-level experts with Dreamer-style model-based reinforcement learning, where latent dynamics and imagined rollouts provide sample-efficient multi-step planning behavior for subsequent distillation.

A standard single-branch recurrent state-space model (RSSM) \citep{hafner2019planet} represents road, route and agent factors in a common latent state, but does not explicitly enforce the asymmetry that road and route context are exogenous to surrounding traffic while agent motion is conditioned on them. During multi-step imagination, transient traffic interactions can therefore become entangled with road context and weaken consistency between predicted agent motion and road topology. Wander therefore uses a road-to-agent RSSM that first maintains road context and then conditions dynamic-agent modeling on that context. Wander specifies the partition directly through structured BEV channels and enforces the unidirectional road-to-agent conditioning during both posterior inference and prior imagination.

As illustrated in Figure~\ref{fig:world-model}, Wander builds on the DreamerV3 RSSM \citep{hafner2025dreamerv3}, but makes three structural changes. First, the encoder is split by BEV semantics into road and agent embeddings, $e_t^r=E_\phi^r(o_t^r,v_t)$ and $e_t^a=E_\phi^a(o_t^a,v_t)$.

Second, the recurrent state is factorized into road and agent branches, $(h_t^r,z_t^r)$ and $(h_t^a,z_t^a)$. Third, the agent transition is conditioned on the current road context, yielding the following road-to-agent RSSM:
\[
\left\{
\begin{array}{@{}ll@{}}
\mathrm{Road:} & h_t^r = F_\phi^r(h_{t-1}^r,z_{t-1}^r,a_{t-1}), \\
& z_t^r \sim q_\phi^r(z_t^r \mid h_t^r,e_t^r), \\
& c_t^r = C_\phi(h_t^r,z_t^r); \\
\mathrm{Agent:} & h_t^a = F_\phi^a(h_{t-1}^a,z_{t-1}^a,a_{t-1},c_t^r), \\
& z_t^a \sim q_\phi^a(z_t^a \mid h_t^a,e_t^a).
\end{array}
\right.
\]
The corresponding prior heads are $p_\phi^r(z_t^r \mid h_t^r)$ and $p_\phi^a(z_t^a \mid h_t^a)=P_\phi^a(h_t^a)$. The road context $c_t^r$ enters only through the agent deterministic transition that produces $h_t^a$. During imagination, the same order is used with prior road context, so predicted agent dynamics remain conditioned on predicted road topology.

The branch states form a joint model state for prediction and control. Road and agent decoders reconstruct their respective BEV components from the corresponding branch states, whereas the reward head, continuation head, actor, and critic use the joint state. This keeps reconstruction semantically localized while preserving a complete state for decision making.

The world-model objective follows DreamerV3, except that reconstruction and KL regularization are applied branch-wise. Let $q_t^b$ and $p_t^b$ denote the posterior and prior of branch $b\in\{r,a\}$; the road prior is parameterized by $h_t^r$, and the agent prior is parameterized by the road-conditioned deterministic state $h_t^a$. The two clipped KL terms are:
\[
\left\{
\begin{array}{@{}rcl@{}}
\mathcal{L}_{dyn}^b &=& \max\!\left(D_{\mathrm{KL}}(\mathrm{sg}(q_t^b)\,\|\,p_t^b),\kappa\right), \\
\mathcal{L}_{rep}^b &=& \max\!\left(D_{\mathrm{KL}}(q_t^b\,\|\,\mathrm{sg}(p_t^b)),\kappa\right),
\qquad b \in \{r,a\}.
\end{array}
\right.
\]

As in DreamerV3, $\mathrm{sg}(\cdot)$ denotes stop-gradient and $\kappa$ is the free-bits threshold. The complete world-model loss is the weighted sum of road/agent reconstruction, reward prediction, continuation prediction, and the branch-wise KL terms above. After world-model learning, each scenario expert is optimized with Dreamer-style imagined actor-critic training on the joint model state. Imagined rollouts use the same road-to-agent transition, and the resulting actor produces a soft teacher distribution $\pi_t^{E,k}$ that carries planning preferences induced by structured latent imagination.

\begin{figure*}[!t]
    \centering
    \includegraphics[width=0.90\textwidth]{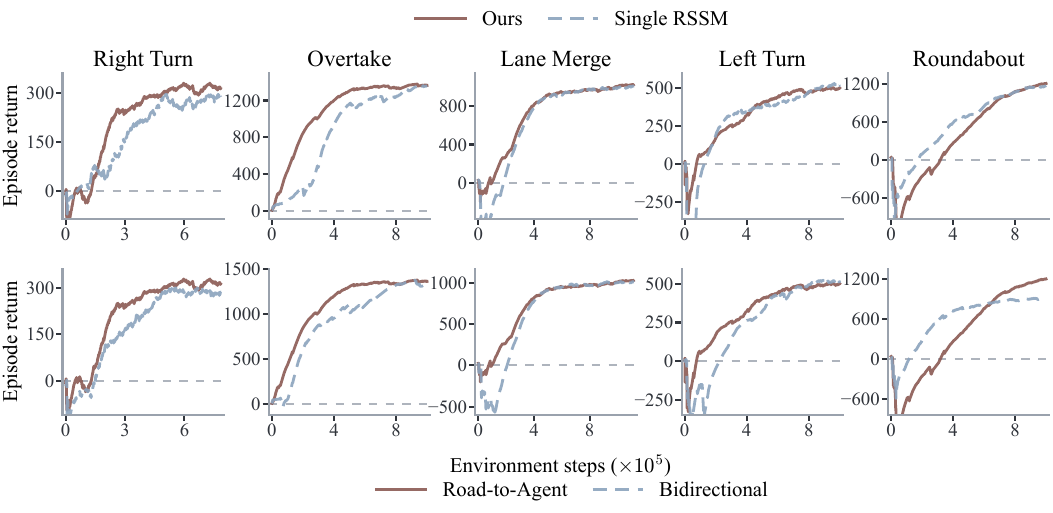}
    \caption{Expert-training curves across five tasks under matched privileged BEV inputs and matched model capacity. Top: Wander versus a DreamerV3-style Single RSSM baseline. Bottom: road-to-agent versus bidirectional road-context updates.}
    \label{fig:rq1-world-model}
\end{figure*}

\subsection{Distilling Experts into a Transformer-MoE Student}

World-model experts are effective teachers but are scenario-specialized and rely on recurrent latent states. Wander distills their planning-informed action distributions into a unified Transformer-MoE student that maps privileged BEV histories directly to actions \citep{rusu2016policy,li2023mpdp}.

Given a history $\tau_t=\{o_{t-H+1},\ldots,o_t\}$, the student splits each privileged BEV state into road and agent channels. As shown in Figure~\ref{fig:student-policy}, separate encoders process the two histories, with ego-motion vectors entering only the agent branch. Road tokens condition agent tokens through causal cross-attention in the Transformer backbone \citep{vaswani2017attention}. At each MoE layer \citep{shazeer2017moe}, the Top-$K$ gate routes tokens according to $G(x_t+\phi(\mathrm{sg}(r_t^{\mathrm{sum}})))$, where $r_t^{\mathrm{sum}}$ is a causal road summary and $x_t$ is the routed token. The stop-gradient injection conditions routing on road topology and route context without allowing router gradients to perturb the road representation.

Offline training uses expert trajectory replay. At every time step, the $k$-th expert provides the soft distribution $\pi_t^{E,k}$ produced from its dual-branch states on the observed trajectory. Retaining this full distribution keeps the expert's relative preference over all actions, not only its top choice. The agent encoder, cross-attention backbone, MoE experts, and action decoder are optimized by per-timestep action KL and an action-group KL, which matches teacher and student distributions after pooling all discrete actions into deceleration, keep, and acceleration groups, with extra weight on the first two. The road branch is directly shaped by eight-step-ahead route-channel prediction and a supervised contrastive loss on pooled road representations, using task IDs only as training labels. Action-distillation gradients also flow to the road branch through cross-attention, preserving road geometry useful for planning. These joint objectives are:

\[
\begin{array}{@{}rcl@{}}
\mathcal{L}_{student}
&=&
\lambda_a \mathcal{L}_{action}
+ \lambda_g \mathcal{L}_{group}
+ \lambda_m \mathcal{L}_{moe} \\
&& {}+ \lambda_r \mathcal{L}_{route}
+ \lambda_c \mathcal{L}_{contrast}, \\
\mathcal{L}_{action}
&=&
\frac{1}{H}\sum_{t=1}^{H}
T^2 D_{\mathrm{KL}}
\left(\pi_{t,T}^{E,k}
\,\|\, \pi_{\theta,T}(\cdot \mid \tau_t)\right).
\end{array}
\]

Here, $T$ is the distillation temperature, $\lambda$ terms are loss weights, and $\pi_{t,T}^{E,k}$ and $\pi_{\theta,T}$ are temperature-scaled distributions. $\mathcal{L}_{moe}$ is a load-balancing regularizer that prevents expert collapse.

At inference, the student receives only causal BEV histories and ego-motion vectors. It computes the two branches, causal cross-attention, and road-conditioned MoE routing, then decodes the final hidden state into $\pi_\theta(\cdot\mid\tau_t)$; deterministic evaluation takes its argmax action. Teacher distributions, future route targets, task IDs, and the two auxiliary heads are not used. The resulting offline-distilled student initializes OPD.

\subsection{On-Policy Distillation on Student-Induced States}

The main limitation of offline distillation is distribution mismatch: the student is trained on expert-visited states but evaluated in closed loop on states induced by its own actions. In closed-loop driving, early action errors can move the student outside the expert demonstration distribution, where no supervision is available and errors accumulate \citep{ross2011dagger,agarwal2024gkd}. OPD addresses this issue without changing the teacher or student architecture; it collects student-induced closed-loop trajectories and relabels them with the experts' full action distributions, providing dense supervision on states the student actually visits.

Our OPD stage follows a batched, iterative collect-relabel-train procedure. Starting from an offline-distilled student checkpoint, the student executes actions to collect closed-loop trajectories, while the corresponding scenario expert relabels the same observations without controlling the environment. At time $t$, the expert updates its RSSM state as $s_t^{E,k}=\mathrm{RSSMObsStep}(s_{t-1}^{E,k},a_{t-1}^S,o_t)$ using the student's actually executed previous action, before the $k$-th expert policy $\pi_E^k$ produces the soft label $\pi_t^{E,k}(\cdot)=\pi_E^k(\cdot\mid s_t^{E,k})$. This recurrence is not an additional teacher control step. Because the RSSM transition is conditioned on the previous action and $o_t$ results from $a_{t-1}^S$, using $a_{t-1}^S$ is required for the teacher states to correspond to the observed student trajectory.

After relabeling, we reuse the per-timestep forward-KL distillation of the student stage on an OPD replay distribution $\mathcal{D}_{\mathrm{OPD}}$, whose primary component is relabeled student trajectories. Let $\pi_t^S(\cdot)=\pi_S(\cdot\mid\tau_t)$ denote the student distribution on a relabeled trajectory. Given the expert soft labels $\pi_t^{E,k}$, the main OPD objective is:

\[
\mathcal{L}_{OPD}=\mathrm{E}_{\mathcal{D}_{\mathrm{OPD}}}\!\left[\widetilde{D}_{\mathrm{KL}}(\pi_t^{E,k}\|\pi_t^S)\right]+\lambda_g\mathcal{L}_{group}.
\]

Here, $\widetilde{D}_{\mathrm{KL}}(\pi^E\|\pi^S)=\min\left(D_{\mathrm{KL}}(\pi^E\|\pi^S),\kappa_{OPD}\right)$ is clipped at $\kappa_{OPD}$ to limit gradients from sharp expert labels in extreme student-induced states. OPD also retains this group loss and its deceleration/keep reweighting for safety-critical alignment.

For stable OPD fine-tuning, we freeze the road branch, agent encoder, and MoE gate: closed-loop distribution shift concentrates in interaction states rather than road geometry, so the offline-learned road representation is kept fixed while the Transformer backbone, MoE experts, and action decoder adapt on relabeled student-induced trajectories.

\section{Experiments}

\subsection{Experimental Setup}

\begin{figure}[t]
    \centering
    \includegraphics[width=\columnwidth]{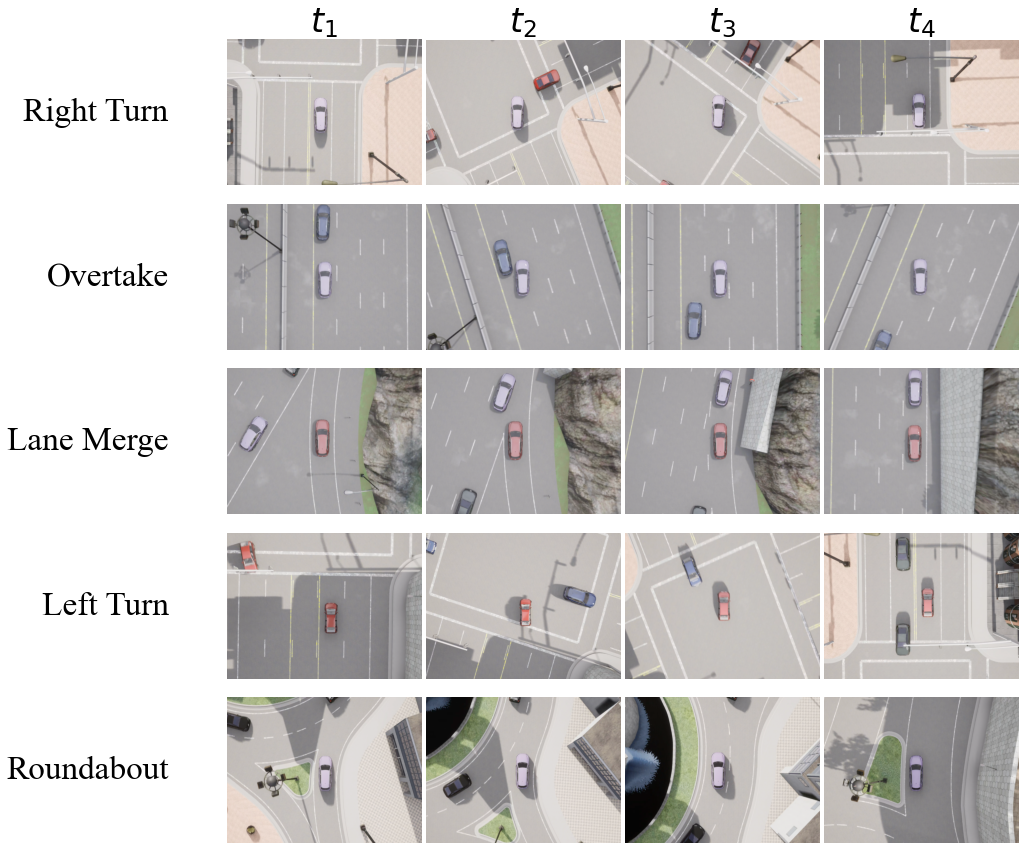}
    \caption{Representative temporally ordered BEV observations from the five closed-loop driving tasks.}
    \label{fig:task-bev-sequences}
\end{figure}

We evaluate Wander on five closed-loop interactive driving tasks from the CarDreamer benchmark \citep{gao2024cardreamer} in CARLA \citep{dosovitskiy2017carla}: left turn, right turn, lane merging, roundabout driving, and overtaking. 
Figure~\ref{fig:task-bev-sequences} visualizes representative BEV simulator trajectories for these tasks.
All methods share the same privileged BEV semantic decision state and discrete action space; observations consist of semantic BEV histories and ego-state vectors, and actions combine discrete acceleration and steering commands; external driving systems differ in observation, teacher type, and training objective, so a direct comparison would not isolate the factors studied here.

The primary metric is closed-loop success rate, defined as the fraction of evaluation episodes in which the ego reaches the goal without a collision, out-of-lane event, or timeout. For expert training, we additionally report episode return over environment steps to compare sample efficiency. Tabulated success rates are computed over three random seeds, with 100 deterministic evaluation episodes per task and seed.

\subsection{World-Model Expert Training}
The top row of Figure~\ref{fig:rq1-world-model} compares Wander with a capacity-matched DreamerV3-style Single RSSM baseline. Both models consume the same privileged BEV inputs and follow the same Dreamer-style expert-training protocol; the baseline encodes all BEV channels with a single recurrent RSSM, whereas Wander factorizes road and agent dynamics and conditions the agent branch on road context.
Wander improves early learning in right turn, overtaking, lane merging, and left turn, and catches up later in roundabout driving.
At the end of training, its curves are higher or comparable in four of the five tasks.
These results indicate that road-to-agent factorization improves expert-training efficiency in several maneuvers while maintaining competitive final expert performance.

The bottom row isolates the directionality of road-context updates within the structured world model, comparing the selected road-to-agent conditioning against bidirectional exchange.
Under this ordering, expert training is more favorable in right turn and overtaking, reaches a higher final return after catching up in roundabout driving, and converges closely to bidirectional exchange in lane merging and left turn.
Roundabout is the longest-horizon task, with the most sustained curvature and continuous interaction, and is where the road-to-agent ordering shows its clearest final-return advantage. We read this as consistent with our design rationale: insulating the road-context state from transient traffic should matter most over long curved episodes, whereas bidirectional coupling can gradually blur route and road context there.

Together, these results support road-to-agent conditioning as the expert configuration used in the remaining stages, where the framework's simulator interaction concentrates.

\begin{table}[!t]
\centering
\small
\setlength{\tabcolsep}{3.5pt}
\begin{tabular}{lrrrr}
\toprule
Task & Expert & Off. Student & Hard BC & DenseFFN \\
\midrule
Right Turn & \textbf{99.7 $\pm$ 0.6} & 91.0 $\pm$ 3.0 & 92.3 $\pm$ 3.2 & 86.3 $\pm$ 3.1 \\
Overtake & \textbf{98.5 $\pm$ 1.4} & 85.0 $\pm$ 1.0 & 88.0 $\pm$ 3.6 & 75.7 $\pm$ 1.2 \\
Lane Merge & \textbf{95.3 $\pm$ 1.5} & 56.3 $\pm$ 8.1 & 61.3 $\pm$ 3.8 & 64.0 $\pm$ 2.6 \\
Roundabout & \textbf{97.5 $\pm$ 2.3} & 81.7 $\pm$ 4.5 & 40.0 $\pm$ 2.0 & 69.0 $\pm$ 3.0 \\
Left Turn & \textbf{98.6 $\pm$ 0.6} & 70.0 $\pm$ 2.6 & 74.7 $\pm$ 2.5 & 66.7 $\pm$ 2.5 \\
\midrule
Mean & \textbf{97.9 $\pm$ 0.5} & 76.8 $\pm$ 1.0 & 71.3 $\pm$ 1.3 & 72.3 $\pm$ 0.8 \\
\bottomrule
\end{tabular}
\caption{Closed-loop success rates (\%). Hard BC uses one-hot action labels, Off. Student uses soft action-distribution distillation, and DenseFFN replaces the MoE module with dense feed-forward layers. Entries are mean $\pm$ sample standard deviation.}
\label{tab:student-expert-headline}
\end{table}

\begin{table}[!t]
\centering
\small
\setlength{\tabcolsep}{0pt}
\begin{tabular*}{\columnwidth}{@{\extracolsep{\fill}}lccccc@{}}
\toprule
Task & Offline & Continue & Fresh & DART & OPD \\
\midrule
Right Turn & 91.0$\pm$3.0 & 88.3$\pm$2.5 & 86.0$\pm$3.6 & 95.0$\pm$2.6 & \textbf{95.3$\pm$1.2} \\
Overtake & 85.0$\pm$1.0 & 90.3$\pm$1.2 & 86.0$\pm$5.3 & 84.3$\pm$5.5 & \textbf{98.7$\pm$1.5} \\
Lane Merge & 56.3$\pm$8.1 & 66.0$\pm$3.5 & 40.0$\pm$3.6 & 64.0$\pm$3.5 & \textbf{86.3$\pm$3.1} \\
Roundabout & 81.7$\pm$4.5 & 26.3$\pm$10.2 & 27.3$\pm$3.2 & 14.7$\pm$1.5 & \textbf{87.7$\pm$3.5} \\
Left Turn & 70.0$\pm$2.6 & 71.3$\pm$4.6 & 61.0$\pm$1.0 & 62.0$\pm$1.0 & \textbf{84.0$\pm$2.0} \\
\midrule
Mean & 76.8$\pm$1.0 & 68.5$\pm$4.0 & 60.1$\pm$2.0 & 64.0$\pm$0.8 & \textbf{90.4$\pm$1.0} \\
\bottomrule
\end{tabular*}
\caption{Closed-loop success rates (\%) after student adaptation. Fresh expert and DART report one-round results from a separate evaluation with an offline baseline of 73.1\%; OPD reports nine rounds. Entries are mean $\pm$ sample standard deviation.}
\label{tab:opd-matched-updates-ablation}
\end{table}

\subsection{Multi-Expert Student Distillation}

Table~\ref{tab:student-expert-headline} shows that offline multi-expert distillation produces a unified student policy but does not by itself recover expert-level closed-loop performance: it reaches 76.8 $\pm$ 1.0\% mean success, compared with 97.9 $\pm$ 0.5\% for the scenario-specific experts. We compare two controls under matched conditions: hard-label behavior cloning at the experts' selected action (Hard BC), and a parameter-matched student that replaces the MoE sublayers with dense feed-forward layers (DenseFFN). The two separate on the hardest tasks: Hard BC slightly exceeds the full student on four tasks but collapses on roundabout driving. DenseFFN falls behind on four tasks, where behaviors conflict across scenarios. We attribute the Hard BC pattern to an optimization effect: a one-hot target concentrates the entire training signal on the expert's selected action, so under a matched update budget the student fits the expert's modal behavior more sharply, but it discards the preference behind that action, which a deviating student must fall back on. The second effect dominates in roundabout driving, where a long horizon makes deviations frequent and sustained interaction leaves several actions viable, so the student must learn from those preferences how to act off the demonstrated trajectory.

\begin{figure}[t]
\centering
\includegraphics[width=\columnwidth]{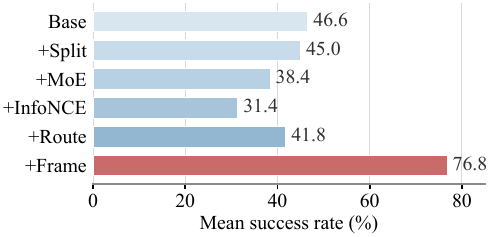}
\caption{Cumulative student ablations before OPD. Modules and losses are added to Base; $+$Frame enables per-frame distillation.}
\label{fig:student-ablation-cumulative}
\end{figure}

Figure~\ref{fig:student-ablation-cumulative} presents cumulative ablations that progressively build the full student. Under sparse supervision, the road--agent split, MoE layers, and road contrastive objective do not improve mean success. Auxiliary route prediction partially recovers performance, while per-frame distillation ($+$Frame), which provides a full action distribution at every step, raises mean success to 76.8\%. The base student with per-frame supervision (Base+Frame) reaches 67.5 $\pm$ 2.9\%. With per-frame supervision enabled, Table~\ref{tab:student-ablation} further shows that removing any individual component reduces mean success by 1.7--6.2 percentage points.

Together with the dense-student comparison above, these results suggest that supervision density and conditional capacity work together: dense per-frame expert targets allow the student to benefit from the architectural components, while conditional capacity helps mitigate performance losses caused by conflicting behaviors across scenarios.

\begin{table}[t]
\centering
\small
\setlength{\tabcolsep}{0pt}
\begin{tabular*}{\columnwidth}{@{\extracolsep{\fill}}cccccc@{}}
\toprule
Full & $-$Route & \begin{tabular}[c]{@{}c@{}}$-$Road\\Routing\end{tabular} & $-$MoE & $-$InfoNCE & $-$Split \\
\midrule
\textbf{76.8\textpm{}1.0} & 75.1\textpm{}1.5 & 73.9\textpm{}1.5 & 72.3\textpm{}0.8 & 71.5\textpm{}0.4 & 70.6\textpm{}2.0 \\
\bottomrule
\end{tabular*}
\caption{Student component ablations before OPD, with per-frame supervision enabled throughout. Each ablation removes one component from Full; values are mean success rates across five tasks (\%, $\pm$ std.).}
\label{tab:student-ablation}
\end{table}

\subsection{On-Policy Distillation}

Table~\ref{tab:opd-matched-updates-ablation} compares OPD with continued offline distillation (Continue) and fine-tuning on newly collected expert rollouts (Fresh expert) or noise-injected expert rollouts (DART \citep{laskey2017dart}). Continued offline distillation changes individual tasks unevenly and reaches 68.5 $\pm$ 4.0\% mean success, whereas OPD reaches 90.4 $\pm$ 1.0\%. Nine OPD rounds use about 0.88M simulator steps, or 15\% of the total for expert training. OPD improves over the offline student on all five tasks, most in lane merging (30.0 points), and outperforms continued offline distillation on every task, most in roundabout driving (61.4 points). Continued offline distillation uses only the fixed expert replay, without the student-induced trajectories collected by OPD. Fresh expert and DART also fall below their corresponding offline baseline, lowering mean success by 13.0 and 9.1 percentage points, respectively. One on-policy round from Hard BC lowers mean success by 20.1 points, compared with a 4.6-point gain for the soft-label pipeline.

In an expert takeover test across all five tasks (TTC $\leq 3$\,s or lane offset $\geq 50\%$ of the out-of-lane limit), experts rescued 97 of 102 triggered episodes that the offline student would otherwise fail.

Roundabout is the most sensitive task: its long horizon and sustained curvature let small deviations compound. Continue reaches 26.3\%, whereas OPD reaches 87.7\%. This pattern supports re-querying experts on student-induced states, where corrective supervision is needed after the student deviates.

\begin{figure}[t]
    \centering
    \includegraphics[width=\columnwidth]{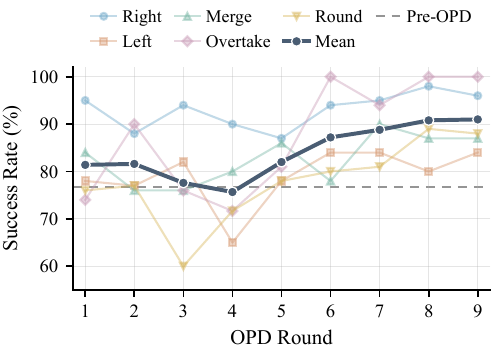}
    \caption{Closed-loop success rates across OPD rounds. Thin lines show task-wise success rates, the dark line shows the task mean, and the dashed line marks the Pre-OPD offline student mean.}
    \label{fig:opd-round-success-rates}
\end{figure}

Figure~\ref{fig:opd-round-success-rates} shows that OPD exhibits early task-dependent fluctuations but improves steadily after the initial rounds, with the mean success rate stabilizing around 90\% in later rounds and remaining well above the Pre-OPD baseline.

Overall, the results support Wander's train-distill-adapt design: structured world models improve early expert learning, multi-expert distillation yields a unified policy, and OPD improves its closed-loop performance.

\section{Conclusion}
This paper presented Wander, a train-distill-adapt framework that separates exploration-intensive policy learning from inference-time driving. Scenario-specific world-model experts absorb simulator interaction and latent planning, while a single Transformer-MoE student acts across scenarios from bounded observation histories, without recurrent world-model state or scenario labels. The experts remain useful after offline distillation: they return during OPD to relabel trajectories the student itself induces. Across five CARLA tasks, the offline student reaches 76.8\% mean success and more optimization on the same replay does not help (68.5\%); re-querying the experts on states the student itself induces reaches 90.4\%.

Wander is currently confined to privileged BEV inputs, discrete actions, and five relatively independent tasks; sensor-based perception, continuous control, and route-level evaluation with longer horizons and mixed maneuvers remain open. Distillation also caps the student at its teachers' level; a natural next step is to combine teacher relabeling with closed-loop reward.

\section*{Acknowledgments}
This work was supported in part by the National Natural Science Foundation of China (52125208, 52472451), and the Fundamental Research Funds for the Central Universities.

\bibliography{WanderReferences}

\end{document}